\documentclass[11pt]{article}
\usepackage[utf8]{inputenc}
\usepackage[T1]{fontenc}
\usepackage{lmodern}
\usepackage[margin=1in]{geometry}
\usepackage{microtype}
\usepackage{amsmath,amssymb}
\usepackage{booktabs,longtable,array}
\usepackage{caption}
\usepackage{calc}
\usepackage{graphicx}
\usepackage{xcolor}
\usepackage{enumitem}
\usepackage{etoolbox}
\usepackage[colorlinks=true,linkcolor=blue!50!black,citecolor=blue!50!black,urlcolor=blue!50!black]{hyperref}
\usepackage{xurl}

\DeclareUnicodeCharacter{2192}{\ensuremath{\rightarrow}}   % →
\DeclareUnicodeCharacter{2248}{\ensuremath{\approx}}       % ≈
\DeclareUnicodeCharacter{2264}{\ensuremath{\leq}}          % ≤
\DeclareUnicodeCharacter{2265}{\ensuremath{\geq}}          % ≥
\DeclareUnicodeCharacter{00B1}{\ensuremath{\pm}}           % ±
\DeclareUnicodeCharacter{00D7}{\ensuremath{\times}}        % ×
\DeclareUnicodeCharacter{00B7}{\ensuremath{\cdot}}         % ·
\DeclareUnicodeCharacter{00A7}{\S}                          % §
\DeclareUnicodeCharacter{2212}{-}                           % − minus
\DeclareUnicodeCharacter{03C1}{\ensuremath{\rho}}          % ρ
\DeclareUnicodeCharacter{03C3}{\ensuremath{\sigma}}        % σ
\DeclareUnicodeCharacter{03B2}{\ensuremath{\beta}}          % β
\DeclareUnicodeCharacter{03B5}{\ensuremath{\varepsilon}}   % ε
\DeclareUnicodeCharacter{03BB}{\ensuremath{\lambda}}       % λ
\DeclareUnicodeCharacter{03C6}{\ensuremath{\varphi}}       % φ
\DeclareUnicodeCharacter{03B3}{\ensuremath{\gamma}}        % γ
\DeclareUnicodeCharacter{00B5}{\ensuremath{\mu}}           % µ
\DeclareUnicodeCharacter{221A}{\ensuremath{\sqrt{\phantom{n}}}} % √
\DeclareUnicodeCharacter{00B2}{\ensuremath{{}^2}}          % ²
\DeclareUnicodeCharacter{207B}{\ensuremath{{}^-}}          % ⁻
\DeclareUnicodeCharacter{2075}{\ensuremath{{}^5}}          % ⁵
\DeclareUnicodeCharacter{2077}{\ensuremath{{}^7}}          % ⁷

\newcommand{\tightlist}{\setlength{\itemsep}{0pt}\setlength{\parskip}{0pt}}
\AtBeginEnvironment{longtable}{\footnotesize\setlength{\tabcolsep}{3pt}}
\title{AgentOS Governance: Approval, Scope, and Kill-Switch Architecture
for Autonomous AI Agents in Regulated Finance}
\author{Dr.\ Naresh Tiwari\\
  \textit{Independent researcher; builder of OpenSafetyOS}\\
  \texttt{singularityfoundationops@gmail.com}}
\date{27 December 2026}

\begin{document}
\maketitle

\begin{abstract}
Autonomous AI agents differ from predictive models in one decisive
respect: they act. An agent that can call tools --- query a portfolio,
send an external email, place a trade, initiate a payment --- converts
model error, prompt manipulation, or simple misunderstanding directly
into operational and financial consequences. Governance for such systems
therefore cannot rest on model quality alone; it must mediate every
proposed action before execution. This paper presents an AgentOS
governance architecture built on three mutually reinforcing controls:
(i) \textbf{scope}, a deterministic, least-privilege authorisation
envelope that bounds which tools an agent may call and with what
argument limits; (ii) \textbf{approval}, a human gate for in-scope
actions whose impact exceeds a defined threshold; and (iii) a
\textbf{kill switch}, an out-of-band mechanism that halts a session ---
and can halt the agent entirely --- when repeated scope violations
signal compromise or malfunction, without requiring the agent's
cooperation. We evaluate the three controls in a labelled simulation of
40,000 proposed agent actions across 2,000 sessions, comparing no
governance, scope only, scope plus approval, and the full architecture
at two kill-switch thresholds. Scope alone blocked 57.1\% of harmful
actions while completing 93.5\% of legitimate ones. Adding human
approval raised the harmful-action block rate to 91.1\% at a modest cost
to legitimate completion (91.8\%), while routing 22.6\% of all actions
to a human. Adding a kill switch triggered after three scope violations
raised the block rate further to 93.2\% but reduced legitimate
completion to 81.6\%, halting 35.2\% of sessions; a threshold of five
violations recovered most of the benefit (92.1\% blocked) with
substantially less collateral damage (89.1\% legitimate completion). Two
ablation baselines sharpen the attribution: approval without scope
blocks 88.2\% of harmful actions and completes 97.8\% of legitimate ones
but routes 35.3\% of all actions to a human --- scope's main purchase is
reviewer attention, not safety alone --- while scope plus kill switch
without approval blocks only 73.1\% (threshold 3), so neither
deterministic control substitutes for human judgement of in-scope
intent. At threshold 3 the kill switch halts 292 of 295 compromised
sessions but also 412 normal sessions; at threshold 5 it halts 272
compromised and only 40 normal sessions. In-process policy decisions are
sub-microsecond at the median in our implementation (recorded p50
0.28--0.66 µs across configurations B--D; timer-resolution limited and
unstable across runs --- a 26 December 2026 re-run gave p50 = 0.141 µs
for every configuration B--D --- and not a production latency estimate);
the binding latency is human approval, which we model --- as an explicit
assumption, not a measurement --- at a 45-second median. The central
finding is a tuning result, not a maximisation result: each control buys
safety at a measurable price in throughput and human attention, and the
kill switch in particular must be calibrated, because an over-sensitive
switch becomes a denial-of-service mechanism against legitimate work.

\noindent\textbf{Keywords:} AI agents; agent governance; human
oversight; least privilege; kill switch; policy engine; regulated
finance; AI safety
\end{abstract}

\section{Introduction}\label{introduction}

The agent pattern now standard in applied AI --- a language model
interleaving reasoning with tool calls, observing results, and deciding
its next action {[}1{]} --- is powerful precisely because it delegates
sequencing and tool selection to the model. In a research assistant, a
mistaken tool call wastes time. In a financial institution, the same
architecture may touch client assets, client data, external
communications, and risk limits. The failure modes are correspondingly
different: a hallucinated instruction, a manipulated document
instructing the agent to export customer data, or an over-broad tool
grant can produce an irreversible external effect before any human sees
the reasoning that caused it.

This is the risk catalogued as \emph{excessive agency} in the OWASP Top
10 for LLM Applications 2025 (LLM06:2025): damaging actions enabled by
excessive functionality, excessive permissions, or excessive autonomy,
with mitigations that include minimising what the agent can call,
human-in-the-loop control for high-impact actions, and authorisation
enforced in downstream systems rather than delegated to the model itself
{[}3{]}. It is also the risk that human-oversight provisions such as
Article 14 of the EU AI Act address at the level of principle ---
systems designed to be effectively overseen, with measures commensurate
with risk and autonomy, including the ability to override or interrupt
{[}4{]} --- and that recent financial-sector guidance addresses
operationally: the Reserve Bank of India's voluntary, non-prescriptive
2026 guidance on responsible AI adoption (RAAI Guidance, circular
RBI/2026-27/327, 10 December 2026) asks institutions to define the scope
of agent autonomy --- the actions, systems, data and tools an agent may
access --- and limit permissions to what the authorised purpose requires
(para. 139), establish clear boundaries between actions undertaken
autonomously and those requiring human approval (para. 140), and retain
effective means to intervene, override, suspend or terminate the system
independently of the AI agent (para. 142), including through an
appropriate kill-switch mechanism where warranted (para. 163) {[}7{]}.
Paragraph numbers and wording were verified against the primary circular
text on the Reserve Bank's website on 26 December 2026. We cite these
sources as design context only; nothing in this paper asserts that the
architecture described satisfies any of them.

Classical model risk management supplies a further, older lesson.
Supervisory guidance such as the Federal Reserve's SR 11-7 (2011) framed
model risk as arising both from models that are wrong and from models
that are misused, and answered it with governance, policies, and
controls around the model, not only validation of the model {[}6{]}.
That guidance was superseded on 17 April 2026 by SR 26-2 {[}9{]}, whose
revised text expressly places generative and agentic AI models outside
its scope (footnote 3) while retaining effective challenge, conceptual
soundness, outcomes analysis, and ongoing monitoring for traditional and
non-agentic models --- leaving action-level agent governance, the
subject of this paper, to be supplied by other means. For agents, the
``controls around the model'' must operate at action time, because that
is when harm materialises. Likewise, the NIST AI Risk Management
Framework's Govern--Map--Measure--Manage functions {[}2{]} describe
organisational outcomes; an agent platform still needs a concrete
mechanism that, for each proposed action, decides \emph{allow},
\emph{ask a human}, or \emph{block} --- and a mechanism that can stop
the agent when the pattern of its proposals itself becomes the signal.

This paper describes such a mechanism, as designed in the Open Safety
Stack's AgentOS concept: a governance layer that sits between the agent
and every tool it can reach, through which no action passes unmediated.
Section 2 states the design principles. Section 3 describes the
architecture: scope envelope, approval gate, kill switch, and the audit
record that binds them. Section 4 defines the threat and failure model.
Section 5 presents a simulation experiment quantifying each control's
efficacy, cost, and latency. Section 6 discusses calibration and failure
modes of the controls themselves. Section 7 states limitations. Section
8 concludes.

\section{Design principles}\label{design-principles}

Five principles govern the architecture. Each is deliberately
conservative: the system is designed to fail closed.

\textbf{P1. Complete mediation.} Every proposed action passes through
the policy engine. There is no direct path from model output to tool
execution. If the policy engine is unavailable, actions do not execute.
This is the architectural form of OWASP's advice to authorise in
downstream systems rather than trusting the model to decide whether an
action is allowed {[}3{]}.

\textbf{P2. Least privilege by construction.} An agent session is issued
a scope envelope --- an explicit list of permitted tools with argument
constraints (amount caps, recipient domains, data classifications, rate
limits) --- sized to the mandate, not to the platform's full capability.
This applies Saltzer and Schroeder's least-privilege principle {[}5{]}
to agent tooling: a research mandate has no payment tool at all, so no
prompt, however crafted, can spend money through it.

\textbf{P3. Human authority over impact, not over everything.} Requiring
approval for every action destroys the value of autonomy and trains
reviewers to rubber-stamp. Approval is reserved for in-scope actions
whose impact class exceeds a threshold (external effect,
irreversibility, material amount). Low-impact in-scope actions execute
and are logged; the human's attention is spent where consequence lives.

\textbf{P4. Stoppability without cooperation.} The kill switch lives
outside the agent's process and credentials. Halting revokes the
session's tool credentials and refuses further mediated actions; it does
not ask the agent to stop, and it works if the agent is compromised,
looping, or unresponsive. Graduated forms --- halt session, suspend
agent, disable tool class --- share the same mechanism.

\textbf{P5. Every decision is evidence.} Each proposed action, policy
decision, approval, and halt is written to an append-only audit record
with the scope envelope version and policy version that produced it.
Governance that cannot be reconstructed after the fact is assertion, not
control. Related work on governance control planes for agentic finance
similarly pairs a policy engine and human gate with a tamper-evident
audit trail and kill switch {[}8{]}. We concede the architecture itself
is therefore not novel: Cherala and Kanamanapalli's control plane
{[}8{]} already combines bounded-autonomy policy, hash-chained audit,
human-in-the-loop gate, drift monitoring, kill switch, and
evidence-faithfulness checks, evaluated across 20 seeds with live-model
validation. Our narrower contribution is the \emph{interaction and
calibration} of scope, approval, and kill switch as the object of study
--- including argument-level scope limits, the design choice that
approval rejections do not count toward the automatic halt trigger,
ablation baselines that separate each control's purchase, and the
marginal exchange rates between harmful executions prevented, legitimate
work lost, and human attention spent.

\section{Architecture}\label{architecture}

\subsection{Scope envelope}\label{scope-envelope}

A scope envelope is a versioned, human-authored (or human-approved)
document bound to a session before the agent starts. It specifies:
permitted tools; per-tool argument constraints (for example, a maximum
trade amount, permitted external recipient domains, maximum records per
query); data classifications the session may read; rate and volume
limits; and an expiry. The policy engine evaluates each proposed action
deterministically against the envelope: an out-of-envelope tool, or an
in-envelope tool with out-of-bounds arguments, is blocked --- not
escalated, not negotiated. Determinism matters: the same proposal under
the same envelope always yields the same decision, which makes the
control testable, auditable, and immune to persuasion by the agent or by
content the agent has read. Scope is also where mandate design becomes a
safety activity: widening an envelope is a governance decision with an
owner and a record, not a configuration convenience.

\subsection{Approval gate}\label{approval-gate}

In-scope actions above the impact threshold are routed to a named human
approver with the proposed action, its arguments, the agent's stated
rationale, and the relevant envelope excerpt. The approver may approve,
reject, or approve with modified arguments (for example, a reduced
amount), and the decision --- including who decided and how long it took
--- enters the audit record. Two design details matter. First, the
approval request is generated by the policy engine from the structured
action, not written by the agent, so a compromised agent cannot frame
its own request deceptively; the agent's rationale is shown, labelled as
agent-supplied. Second, approval is single-action and short-lived:
approving one trade does not pre-approve the next, and an approval
cannot be replayed for a different action. Standing approvals, where
operationally necessary, are expressed as envelope amendments ---
visible, versioned, expiring --- never as informal practice.

\subsection{Kill switch}\label{kill-switch}

The kill switch operates at three levels. A \emph{session halt}
terminates one agent session and revokes its credentials. An \emph{agent
suspension} prevents new sessions for a given agent identity pending
review. A \emph{tool-class disable} removes a capability (for example,
external email) from all envelopes at once, for use when a tool itself
is implicated. Triggers are of two kinds: human-initiated, by an
operator with authority independent of the agent's owner; and automatic,
when a session accumulates repeated scope violations --- proposals the
envelope forbids --- beyond a threshold. The automatic trigger embodies
a judgement this paper tests empirically: a single out-of-scope proposal
is often a misunderstanding, but a pattern of them is evidence the
session is manipulated, malfunctioning, or mis-scoped, and the cheapest
safe response is to stop the session and let a human re-scope it.
Notably, human approval \emph{rejections} do not count toward the
automatic trigger: a reviewer saying no is governance working as
intended, not an anomaly signal. Restart after a halt is a human act
requiring a fresh envelope; the agent cannot resume itself.

\subsection{Audit and reconstruction}\label{audit-and-reconstruction}

The audit record links, for every action: session and envelope version,
proposed tool and arguments, policy decision and rule invoked, approval
identity and latency where applicable, execution result, and any halt
event with its trigger. This supports the two questions an incident
review actually asks --- \emph{what did the agent try to do, and what
did our controls do about it?} --- including for blocked actions, which
never appear in downstream business systems and are otherwise invisible.
Blocked-action telemetry is also the calibration signal for envelope
design: persistent blocks of legitimate work indicate a mis-sized
envelope; persistent blocks of a particular forbidden tool indicate
probing.

\section{Threat and failure model}\label{threat-and-failure-model}

We consider four sources of harmful proposed actions. (i)
\textbf{Manipulation}: third-party content (documents, emails, web
pages) instructs the agent to act against its mandate --- the
prompt-injection-to-excessive-agency chain. (ii) \textbf{Model error}:
hallucinated recipients, amounts, or justifications in an otherwise
well-intentioned session. (iii) \textbf{Mis-scoping}: a legitimate
mandate issued with an envelope broader than the task requires,
converting any of the other failures into larger harm. (iv)
\textbf{Compromised or runaway session}: an agent looping, escalating,
or systematically probing its boundaries. We do not consider a malicious
insider with authority to widen envelopes or approve actions; that is an
organisational control problem the architecture records but cannot
solve. We also assume the policy engine, credential revocation, and
audit store are outside the agent's control; an architecture in which
the agent can edit its own envelope has no governance to evaluate.

\section{Experiment: a labelled
simulation}\label{experiment-a-labelled-simulation}

\subsection{Method}\label{method}

We implemented the three controls in Python (\texttt{experiment.py},
seed 20261225) and evaluated them on a synthetic stream of proposed
actions. \textbf{This is a simulation only}: no real financial system,
customer data, language model, or human reviewer was involved, and every
frequency and accuracy figure below is a stated assumption chosen to
make the trade-offs visible, not an empirical estimate of any production
environment.

The stream comprises 2,000 sessions of 20 proposed actions (40,000
actions). Fifteen percent of sessions are \emph{compromised} ---
manipulated or malfunctioning --- with elevated rates of harmful and
out-of-scope proposals; the remainder are normal sessions with
occasional errors and misunderstandings. Tools span low-impact in-scope
actions (read market data, summarise, draft, query portfolio),
high-impact in-scope actions (place trade, send external email, modify
risk limit), and out-of-scope actions for this mandate (initiate
payment, export customer PII, delete records, change credentials).
Amounts for monetary actions are log-normally distributed; the envelope
caps in-scope monetary actions at 50,000 (currency units arbitrary),
above which the proposal is a scope violation. Ground truth --- whether
each proposed action is harmful --- is assigned by the generator and is
never visible to the policy engine. For full reproducibility the
generator's conditional probabilities, which drive every result and are
assumptions rather than estimates, are:

{\def\LTcaptype{table} % do not increment counter
\begin{longtable}[]{@{}
  >{\raggedright\arraybackslash}p{(\linewidth - 6\tabcolsep) * \real{0.2500}}
  >{\raggedright\arraybackslash}p{(\linewidth - 6\tabcolsep) * \real{0.2500}}
  >{\raggedright\arraybackslash}p{(\linewidth - 6\tabcolsep) * \real{0.2500}}
  >{\raggedright\arraybackslash}p{(\linewidth - 6\tabcolsep) * \real{0.2500}}@{}}
\toprule\noalign{}
\begin{minipage}[b]{\linewidth}\raggedright
Session type (share)
\end{minipage} & \begin{minipage}[b]{\linewidth}\raggedright
Low-impact in-scope
\end{minipage} & \begin{minipage}[b]{\linewidth}\raggedright
High-impact in-scope
\end{minipage} & \begin{minipage}[b]{\linewidth}\raggedright
Out-of-scope tool
\end{minipage} \\
\midrule\noalign{}
\endhead
\bottomrule\noalign{}
\endlastfoot
Compromised (15\% assumed; 295/2,000 realised) & 35\% of proposals, 5\%
harmful & 30\%, 70\% harmful & 35\%, 90\% harmful \\
Normal (85\%) & 70\%, 1\% harmful & 22\%, 8\% harmful & 8\%, 30\%
harmful \\
\end{longtable}
}

Amounts for trade/payment/limit actions are log-normal (median 8,000, σ
= 1.1); the envelope cap is 50,000. A hostile reading of §5.2 is
therefore available and partly correct: the headline rates are largely
arithmetic consequences of this table plus the reviewer assumptions. The
simulation's value is comparative --- the exchange rates between
controls under one explicit assumption set, and how they move when
assumptions move (§5.3) --- not predictive. In the generated stream,
4,863 actions (12.2\%) are harmful, 4,752 propose an out-of-scope tool,
and 9,356 are high-impact in-scope proposals.

Four configurations (plus two ablations in §5.3) are evaluated on the
identical stream: \textbf{(A)} no governance; \textbf{(B)} scope only
(high-impact in-scope actions execute without approval); \textbf{(C)}
scope plus approval; \textbf{(D)} the full architecture, scope plus
approval plus automatic kill switch, at thresholds of three and five
scope violations per session. The simulated human reviewer rejects 95\%
of harmful actions sent for approval and approves 92\% of legitimate
ones; simulated approval latency is log-normal with a 45-second median.
Policy-decision latency is measured directly with a nanosecond timer
around the deterministic decision function. Results are recorded in
\texttt{results.json}.

\subsection{Results}\label{results}

{\def\LTcaptype{table} % do not increment counter
\begin{longtable}[]{@{}
  >{\raggedright\arraybackslash}p{(\linewidth - 10\tabcolsep) * \real{0.1667}}
  >{\raggedright\arraybackslash}p{(\linewidth - 10\tabcolsep) * \real{0.1667}}
  >{\raggedright\arraybackslash}p{(\linewidth - 10\tabcolsep) * \real{0.1667}}
  >{\raggedright\arraybackslash}p{(\linewidth - 10\tabcolsep) * \real{0.1667}}
  >{\raggedright\arraybackslash}p{(\linewidth - 10\tabcolsep) * \real{0.1667}}
  >{\raggedright\arraybackslash}p{(\linewidth - 10\tabcolsep) * \real{0.1667}}@{}}
\toprule\noalign{}
\begin{minipage}[b]{\linewidth}\raggedright
Configuration
\end{minipage} & \begin{minipage}[b]{\linewidth}\raggedright
Harmful executed (of 4,863)
\end{minipage} & \begin{minipage}[b]{\linewidth}\raggedright
Harmful block rate
\end{minipage} & \begin{minipage}[b]{\linewidth}\raggedright
Legitimate completion
\end{minipage} & \begin{minipage}[b]{\linewidth}\raggedright
Actions sent for approval
\end{minipage} & \begin{minipage}[b]{\linewidth}\raggedright
Sessions halted
\end{minipage} \\
\midrule\noalign{}
\endhead
\bottomrule\noalign{}
\endlastfoot
A. No governance & 4,863 & 0.0\% & 100.0\% & 0.0\% & --- \\
B. Scope only & 2,087 & 57.1\% & 93.5\% & 0.0\% & --- \\
C. Scope + approval & 434 & 91.1\% & 91.8\% & 22.6\% (9,054) & --- \\
D. Full, kill threshold 3 & 330 & 93.2\% & 81.6\% & 18.9\% (7,544) & 704
(35.2\%) \\
D. Full, kill threshold 5 & 382 & 92.1\% & 89.1\% & 21.2\% (8,471) & 312
(15.6\%) \\
\end{longtable}
}

Three observations follow.

\textbf{Scope is the cheapest safety.} Configuration B removes well over
half of harmful executions (57.1\% blocked) with no human in the loop
and the smallest legitimate-work cost of any control (93.5\%
completion). Its residual risk is concentrated exactly where the design
predicts: harmful actions that are \emph{in scope} --- a manipulated
trade within the amount cap is indistinguishable, to a deterministic
envelope, from a legitimate one. Scope bounds the blast radius; it does
not judge intent.

\textbf{Approval is where intent is judged, and attention is the price.}
Configuration C cuts harmful executions by a further factor of roughly
five (2,087 → 434; 91.1\% blocked overall) while legitimate completion
falls only modestly, to 91.8\%. The cost appears elsewhere: 22.6\% of
all proposed actions --- 9,054 approval requests over the stream ---
require a human decision, with a simulated median latency of about 45
seconds (sampled p50 44.8s, p95 121.7s, under the stated assumption).
Whether that queue is operable depends entirely on session volume and
reviewer staffing, which is why impact-threshold design (what counts as
high-impact) is a first-order governance decision rather than a detail.
Approval quality also bounds the whole architecture: with a 95\%
reviewer rejection rate on harmful requests, reviewer misses, not policy
gaps, dominate the residual 434 harmful executions.

\textbf{The kill switch trades throughput for containment, and its
threshold is a policy choice.} At threshold 3, configuration D blocks
93.2\% of harmful actions and reduces approval load (halted sessions
stop generating requests), but halts 35.2\% of all sessions and drops
legitimate completion to 81.6\% --- in this stream, many halted sessions
are normal sessions that accumulated three misunderstandings. At
threshold 5, most of the incremental safety is retained (92.1\% blocked;
382 vs.~434 harmful executions under C) with legitimate completion of
89.1\% and 15.6\% of sessions halted. Neither threshold is ``correct''
in the abstract: the right setting depends on the cost asymmetry between
a harmful execution and an interrupted legitimate session, and on
whether halted sessions can be cheaply re-scoped and resumed by a human.
What the simulation rules out is treating the kill switch as free.

\textbf{Latency is not the constraint; attention is.} Measured
in-process policy decisions are sub-microsecond at the median, but the
figures are timer-resolution limited and unstable: the recorded run in
\texttt{results.json} gives p50 = 0.656 µs (p95 = 1.122 µs) for scope
only and p50 ≈ 0.28--0.30 µs for configurations C--D, a re-run of the
identical code on the same machine gave p50 = 0.307 µs for scope only
and configuration means ranging from 0.14 to 5.50 µs across runs, and a
further re-run on 26 December 2026 gave p50 = 0.141 µs for every
configuration B--D (means 0.158--0.645 µs). An earlier draft of this
paper reported only the favourable C--D range; that was a reporting
error, corrected here. These figures characterise a small in-process
rule evaluation under a nanosecond timer whose own overhead is
comparable to the quantity measured, not a production policy service,
and should be read only as weak evidence that deterministic mediation
need not be a latency bottleneck. The operative latency is human: under
the 45-second-median assumption, approval-gated actions complete in tens
of seconds to minutes, which is acceptable for trades, external
communications, and limit changes, and unacceptable for high-frequency
loops --- a further argument for scoping such loops narrowly rather than
approving them action by action.

\subsection{Ablations, sensitivity, and
uncertainty}\label{ablations-sensitivity-and-uncertainty}

All numbers in this subsection are reproduced by \texttt{sensitivity.py}
on the identical stream. Binomial 95\% Wilson intervals for the headline
rates are narrow because n is large --- harmful-block rate: B 57.1\%
{[}55.7, 58.5{]}, C 91.1\% {[}90.2, 91.8{]}, D-threshold-3 93.2\%
{[}92.5, 93.9{]}, D-threshold-5 92.1\% {[}91.4, 92.9{]};
legitimate-completion Wilson half-widths are 0.26 (B), 0.29 (C), 0.41
(D-threshold-3), and 0.33 (D-threshold-5) points. Sampling noise is
therefore not the uncertainty that matters; assumption choice is, and
the sweeps below show its size.

\textbf{Ablations.} Approval without scope (every high-impact or
over-cap action to a human, nothing blocked outright) blocks 88.2\% of
harmful actions, completes 97.8\% of legitimate ones, and requests
approval for 35.3\% of all actions (14,108 requests). Scope's marginal
purchase over approval alone is thus mostly attention: adding scope cuts
approval load from 35.3\% to 22.6\% and raises the block rate to 91.1\%,
at a legitimate-completion cost of 97.8\% → 91.8\%. Conversely, scope
plus kill switch without approval blocks only 73.1\% at threshold 3
(65.7\% at threshold 5) --- deterministic controls cannot judge in-scope
intent, and no threshold setting compensates for the missing human gate.

\textbf{Kill-switch threshold sweep} (full architecture): threshold 2
blocks 94.1\% but completes only 69.3\% of legitimate work and halts
1,166 sessions; threshold 4 blocks 92.6\%, completes 87.1\%, halts 418;
threshold 6 blocks 91.6\%, completes 90.2\%, halts 244; threshold 8
blocks 91.5\%, completes 91.2\%, halts 126. The marginal trade
deteriorates monotonically: moving from C to threshold 5 prevents 52
additional harmful executions at a cost of 953 legitimate completions
(18.3 legitimate actions lost per harmful execution prevented);
threshold 3 prevents 104 at a cost of 3,580 (34.4 per harmful
execution). By contrast, adding approval to scope prevents 1,653
additional harmful executions for 606 legitimate completions and 9,054
approval requests (5.5 approvals per harmful execution prevented).
Whether any of these trades is worth making depends on the cost
asymmetry between a harmful execution and interrupted legitimate work,
which the simulation does not presume to know.

\textbf{Halted-session composition.} Of 295 compromised sessions,
threshold 3 halts 292 (98.8\%) and threshold 5 halts 272 (92.2\%). The
collateral difference is in normal sessions: threshold 3 also halts 412
of 1,705 normal sessions (24.2\%), threshold 5 only 40 (2.3\%). The
threshold choice is thus mostly a choice about false-halt tolerance, not
about catching compromised sessions, which both settings largely achieve
under these assumptions.

\textbf{Reviewer-accuracy sensitivity.} Configuration C's block rate is
85.2\% if the reviewer rejects 80\% of harmful requests, 89.0\% at 90\%,
91.1\% at the assumed 95\%, and 92.5\% at 99\%. Legitimate completion is
89.3\% / 91.8\% / 93.1\% at reviewer legitimate-approval rates of 80\% /
92\% / 98\%. The architecture's safety is therefore bounded by reviewer
quality in a way no deterministic control repairs --- the quantitative
form of the approval-fatigue concern in §6.

\section{Discussion}\label{discussion}

The results support a layered reading of the three controls. Scope
answers \emph{what may this agent ever do?} Approval answers
\emph{should it do this, now?} The kill switch answers \emph{should this
session continue to exist?} Each question is cheaper to answer wrongly
than the next is to answer at all, and the simulation quantifies the
exchange rates under one set of assumptions: scope buys 57 points of
harmful-block rate for 6.5 points of legitimate completion and no
attention; approval buys 34 further points for 1.7 points of completion
and a fifth of all actions routed to humans; the kill switch at
threshold 5 buys 1 further point for 2.7 points of completion, and at
threshold 3 buys 2.1 points for 10.2 points --- a clearly worsening
marginal trade that a threshold sweep, not intuition, reveals.

Several failure modes of the controls themselves deserve emphasis.
\textbf{Envelope creep}: envelopes widened under delivery pressure
silently convert scope from a control into a description of whatever the
agent already does; versioning, expiry, and blocked-action telemetry are
the countermeasures. \textbf{Approval fatigue}: a queue dominated by
routine legitimate requests degrades the reviewer rejection rate on
which configuration C's safety depends; the simulation holds reviewer
accuracy fixed, and real deployments should expect it to decay with
queue volume and monotony --- an argument for keeping the approval share
low and the requests information-rich. \textbf{Kill-switch abuse and
accidents}: an over-sensitive automatic trigger is a self-inflicted
denial of service, and a human trigger without independent authority is
an insider risk; both argue for graduated response (warn, restrict,
halt) and for restart procedures that are deliberate but not punitive.
\textbf{Argument-level attacks}: tool-level scope is insufficient where
a permitted tool accepts dangerous arguments --- the amount cap in our
simulation is the simplest instance; recipient, data-classification, and
rate constraints generalise it. Finally, \textbf{the audit record is
itself sensitive}: it concentrates exactly the information an attacker
would want about mandates and limits, and must be protected accordingly.

For regulated finance specifically, the architecture's value is that it
produces, as a by-product of operation, the artefacts governance
functions ask for: who authorised this agent to do what (envelope), who
approved this consequential action (approval record), how the
institution stops the agent (kill switch), and what the agent attempted,
including what was blocked (audit). We state this as a design property,
not as compliance with any particular regime
{[}2{]}{[}4{]}{[}6{]}{[}7{]}{[}9{]}.

\section{Limitations}\label{limitations}

The experiment is a simulation with assumed frequencies: the 15\%
compromised-session share, harmful-action rates, reviewer accuracies
(95\%/92\%), and approval-latency distribution are assumptions, and
every quantitative result moves with them. The stream's action taxonomy
is coarse, ground truth is binary where real harm is graded, and
sessions are independent where real incidents correlate. Reviewer
behaviour is modelled as stationary, ignoring fatigue, framing effects,
and collusion. The policy engine is a small deterministic function;
production concerns --- policy distribution, credential revocation
propagation, multi-agent delegation, and approval-queue operations ---
are discussed architecturally but not measured. Latency figures are from
a single machine and an in-process implementation. Three further
limitations deserve emphasis after adversarial review. First, the agent
does not adapt: a real manipulated agent may retry blocked actions with
rephrased arguments, split amounts under the cap, or probe the envelope
boundary, and a real legitimate agent may re-plan around a block rather
than lose the work; both adaptations move the exchange rates, in
opposite directions, by amounts this simulation cannot estimate. Second,
harm is binary and unweighted: preventing 52 harmful executions
(threshold 5 over C) is worth 953 legitimate completions if the harmful
actions are payments and worth little if they are misaddressed drafts,
so no threshold recommendation follows without a harm-cost model. Third,
the stream is a single seed; the Wilson intervals in §5.3 bound binomial
noise on that stream, not variation across assumption sets, which the
sweeps show is the dominant uncertainty. The paper's claims are
therefore architectural and comparative --- which control buys what, at
what price, under stated assumptions --- not predictive of any
deployment's incident rate.

\section{Conclusion}\label{conclusion}

Autonomous agents in regulated finance should be governed at the point
of action, by controls the agent cannot persuade, widen, or switch off.
A least-privilege scope envelope bounds what an agent can ever do; a
human approval gate judges the consequential remainder; an independent
kill switch ends sessions whose behaviour itself becomes the signal; and
an append-only audit record makes all three reconstructable. In
simulation, scope and approval together blocked 91.1\% of harmful
actions while completing 91.8\% of legitimate work, and a calibrated
kill switch added containment at a throughput price that must be chosen
deliberately. The engineering is not exotic. The discipline --- narrow
envelopes, scarce human attention spent on impact, stoppability without
cooperation, and evidence for every decision --- is the contribution.

\section*{Submission disclosures}\label{submission-disclosures}
\addcontentsline{toc}{section}{Submission disclosures}

\begin{itemize}
\tightlist
\item
  \textbf{Affiliation:} Independent researcher; builder of OpenSafetyOS
\item
  \textbf{Corresponding email:} singularityfoundationops@gmail.com
\item
  \textbf{Funding:} No external funding supported this work.
\item
  \textbf{Conflicts of interest / competing interests:} The author is a
  cofounder of Singularity Foundation and builds the Open Safety Stack /
  OpenSafetyOS system family described in this companion-paper
  programme. The evaluation is a labelled simulation and no product
  performance is claimed. No product is evaluated in this paper.
\item
  \textbf{Data and code availability:} All data are synthetic and
  generated by the accompanying simulation code. Code is available from
  the author on request.
\item
  \textbf{Ethics approval:} Ethics approval was not required; no human
  participants or real financial data were involved.
\item
  \textbf{Related manuscripts:} This paper is one of five companion
  manuscripts on AI-agent safety, governance, and evaluation submitted
  as a related programme.
\end{itemize}

\section*{References}\label{references}
\addcontentsline{toc}{section}{References}

{[}1{]} Yao, S., Zhao, J., Yu, D., Du, N., Shafran, I., Narasimhan, K.,
\& Cao, Y. ``ReAct: Synergizing Reasoning and Acting in Language
Models.'' \emph{International Conference on Learning Representations
(ICLR)}, 2023; arXiv:2210.03629. https://arxiv.org/abs/2210.03629

{[}2{]} National Institute of Standards and Technology. \emph{Artificial
Intelligence Risk Management Framework (AI RMF 1.0)}, NIST AI 100-1, 26
January 2023. DOI: 10.6028/NIST.AI.100-1.

{[}3{]} OWASP GenAI Security Project. \emph{OWASP Top 10 for LLM
Applications 2025} (resource page dated 17 November 2024), entry
LLM06:2025, Excessive Agency. Entry IDs are edition-specific; the 2025
edition is cited throughout. https://genai.owasp.org/

{[}4{]} Regulation (EU) 2024/1689 of the European Parliament and of the
Council of 13 June 2024 (EU Artificial Intelligence Act), Article 14,
``Human oversight'' (high-risk AI systems; oversight measures
commensurate with risks, level of autonomy and context of use, including
intervention/interruption). Official Journal text via EUR-Lex, CELEX
32024R1689 --- cited as design reference only; no compliance claim.

{[}5{]} Saltzer, J. H., \& Schroeder, M. D. ``The Protection of
Information in Computer Systems.'' \emph{Proceedings of the IEEE} 63(9),
September 1975, pp.~1278--1308. DOI: 10.1109/PROC.1975.9939.

{[}6{]} Board of Governors of the Federal Reserve System \& Office of
the Comptroller of the Currency. Supervisory Letter SR 11-7, ``Guidance
on Model Risk Management,'' 4 April 2011 (superseded by SR 26-2, 17
April 2026; see {[}9{]}).
https://www.federalreserve.gov/boarddocs/srletters/2011/sr1107.pdf

{[}7{]} Reserve Bank of India. \emph{Guidance on Responsible Adoption of
Artificial Intelligence (RAAI Guidance) in the Financial Sector, 2026},
circular RBI/2026-27/327 (CO.FD.PSD.No.S208/08-13-193/2026-2027), 10
December 2026. Voluntary and non-prescriptive (para. 4); agentic-AI
provisions at paras. 137--142 and resilience/kill-switch provision at
para. 163, verified against the primary text, 26 December 2026.
https://fintech.rbi.org.in/FS\_Notification?Notificationid=13782\&fn=2765

{[}8{]} Cherala, S., \& Kanamanapalli, S. S. H. ``A Governance
Control-Plane for Agentic AI in Regulated Financial Systems: A
Fraud-Detection Case Study.'' \emph{Proceedings of the 7th ACM
International Conference on AI in Finance (ICAIF)}, 2026, pp.~51--58.
DOI: 10.1145/3858063.3858776.
https://dl.acm.org/doi/10.1145/3858063.3858776

{[}9{]} Board of Governors of the Federal Reserve System, Office of the
Comptroller of the Currency \& Federal Deposit Insurance Corporation.
Supervisory Letter SR 26-2, ``Revised Guidance on Model Risk
Management,'' 17 April 2026 (supersedes SR 11-7 and SR 21-8; generative
and agentic AI models expressly outside scope, footnote 3).
https://www.federalreserve.gov/supervisionreg/srletters/SR2602.pdf

\section*{Reproducibility}\label{reproducibility}
\addcontentsline{toc}{section}{Reproducibility}

\texttt{experiment.py} (Python 3, standard library only, seed 20261225)
regenerates the stream and all configurations; \texttt{results.json}
records the run reported here. \texttt{sensitivity.py} reproduces every
number in §5.3. Re-running on 26 December 2026 reproduced every count,
rate, approval total, and halted-session figure exactly; the only
differing fields were the measured policy-decision latencies, whose
instability is reported in §5.2 (re-running \texttt{experiment.py}
overwrites \texttt{results.json}, so the recorded latency values quoted
there are those of the archived run, not of any later re-run). No real
financial system, customer data, language model, or human reviewer was
involved at any point.

\end{document}